%% file: main.tex
\ifdefined\pdfoutput \pdfoutput=1 \fi
\RequirePackage[OT1]{fontenc}
\documentclass[letterpaper,10pt,conference]{ieeeconf}  %

\IEEEoverridecommandlockouts                              %

\usepackage{graphics} %
\usepackage{epsfig} %
\usepackage{mathptmx} %
\usepackage{times} %
\usepackage{amsmath} %
\usepackage{amssymb}  %
\usepackage{cite}
\usepackage{graphicx}
\usepackage{textcomp}
\usepackage{xcolor}
\usepackage{multirow}
\usepackage{url}
\graphicspath{{figures/}}

\newcommand{\vect}[1]{\mathbf{#1}}
\newcommand{\ourmethod}{Radar2Cam}

\title{Radar2Cam: 4D-Radar-to-Camera Image Generation\\with Detector Consistency and Camera-Plane Radar Tokens}

\author{Yumin Han and Dong-Hee Paek$^{*}$%
\thanks{$^{*}$Corresponding author}%
\thanks{Y. Han and D.-H. Paek are with the Department of Mobility Science and Engineering, Korea University, Sejong 30019, Republic of Korea.}%
\thanks{This work has been submitted to the IEEE for possible publication. Copyright may be transferred without notice, after which this version may no longer be accessible.}%
}

\begin{document}

\maketitle
\thispagestyle{empty}
\pagestyle{empty}

\input{tex/abstract}


\input{tex/introduction}
\input{tex/related_work}
\input{tex/method}
\input{tex/experiments}
\input{tex/conclusion}

\input{main.bbl}

\end{document}

%% file: tex/abstract.tex
\begin{abstract}
Cameras lose vehicles at night and in bad weather, whereas 4D imaging radar keeps measuring, but its sparse point cloud is not intuitive to a human. A camera view generated from radar could serve remote operators and camera-based models in an intuitive form, but only if its vehicles can be found, and we show that a generator can come much closer to the real image without rendering more detectable vehicles. We therefore make detectability a training objective: a radar-gated detector-consistency loss, used only in training, asks a frozen detector to find in the generated image the vehicles that the radar observed. We pair it with \ourmethod{}, a generator that keeps height in a sparse 3D encoder, projects every active voxel onto camera-plane tokens with the sensor calibration and fuses the tokens per cell, with 28\% of the parameters of a projected-raster U-Net. On a held-out, sequence-disjoint highway test of K-Radar, the loss raises the vehicle recall of a frozen evaluator from 0.067 to 0.113 for \ourmethod{} and from 0.067 to 0.094 for the raster U-Net, also under a detector that shares no weight with training and at matched false positives. The gain is tied to the measured radar: recall with radar from another sequence is unchanged by the loss, and recall falls to 0.011 when only the radar points on the vehicles are removed. With the loss on both generators, \ourmethod{} is far closer to the real image (LPIPS 0.315 versus 0.411) and reaches about twice the recall in the night sequence (0.179 versus 0.088), at similar recall by day.
\end{abstract}

%% file: tex/introduction.tex
\section{Introduction}\label{sec_intro}

Camera images degrade at night, in glare and in precipitation, whereas 4D imaging radar measures range, azimuth and elevation in these conditions~\cite{radar_survey,kradar}. Radar data, however, are not intuitive to a human: a sparse, noisy point cloud is hard to read, and radar detectors reduce it to boxes~\cite{rtnhplus}. Remote operators~\cite{teleoperation} and camera-centric models, up to vision-language-action models~\cite{opendrivevla}, consume images. A camera view generated from radar presents what the radar measured in a form that people and such models can use directly, also when the camera fails.

Radar measures geometry but not appearance. What matters in a generated view is whether vehicles appear where they are, in a form that a camera detector finds. Pixel and perceptual similarity scores~\cite{ssim,lpips} compare whole images and do not measure this directly, and earlier radar-to-camera studies report image error or detection counts without box matching~\cite{djadkin2023scene}.

We propose \ourmethod{} (Fig.~\ref{fig_method}). A sparse 3D encoder keeps height; every active voxel centre is projected with the sensor calibration onto camera-plane cells that store its feature as a token, each cell fuses its tokens, and a convolutional decoder renders the image. Training adds a \emph{radar-gated detector-consistency loss}: a frozen detector must produce, on the generated image, the detections that it produces on the paired real image, restricted to labelled vehicles on which the radar has returns. The loss leaves inference unchanged.

We evaluate on K-Radar~\cite{kradar}, split by sequence with two highway sequences held out, with image-similarity scores and with vehicle recall and false positives under a frozen COCO detector~\cite{fasterrcnn,coco} that is not used in training.

The generator alone is much closer to the real image than a raster U-Net baseline (LPIPS 0.320 against 0.411) with 28\% of its parameters, yet the evaluator finds no more vehicles in its images: image similarity does not imply detectability. The loss raises the recall of \ourmethod{} from 0.067 to 0.113 and that of the raster U-Net from 0.067 to 0.094, also under a detector sharing no weight with the training detector and at matched false positives. The gain is tied to the measured radar: recall falls to 0.011 when only the radar returns on the vehicles are removed. With the loss on both generators, \ourmethod{} reaches about twice the recall in the night sequence (0.179 against 0.088) at similar recall by day. Its vehicles follow the radar, whereas the day or night appearance, and with it part of the similarity, follows the per-sequence calibration.

Our contributions are:
\begin{itemize}
    \item A radar-gated detector-consistency loss that makes detectability a training objective; it raises the recall of both generators that we test, and its gain is tied to the measured radar.
    \item \ourmethod{}, a generator with height-preserving camera-plane radar tokens and 28\% of the parameters of the raster baseline.
    \item An evaluation on K-Radar with box-matched detection, radar-input and calibration controls and ablations that separates what the loss and the generator contribute.
\end{itemize}

%% file: tex/related_work.tex
\section{Related Work}\label{sec_related}

Points2Pix generates RGB images from LiDAR~\cite{pc2image}. For radar, RadarHD produces LiDAR-like point clouds~\cite{radarhd}, and other studies synthesise camera images with multi-generator GANs, range-Doppler maps or points plus vehicle speed~\cite{lekic2019cmggan,genradar,dvorecki2022human}. Djadkin projects the points of a stationary roadside radar onto the camera plane and compares GAN, diffusion and hybrid generators on this raster~\cite{djadkin2023scene}; its GAN generator, an Attention U-Net, trained with our recipe, is our baseline.

Paired image translation uses conditional GANs~\cite{pix2pix,pix2pixhd} with perceptual~\cite{lpips} or frequency~\cite{ffl} losses; \ourmethod{} follows this route, whose single forward pass keeps generation above the radar frame rate. Perceptual losses compare features of a fixed network, and task-consistency losses keep the predictions of a fixed task network across translation~\cite{cycada}, and task-driven super-resolution trains the image network through the loss of a detector~\cite{tdsr}; our detector-consistency loss acts on the box-level outputs of a frozen detector, is gated to the vehicles that the radar observed and is averaged over random warps as in expectation over transformation~\cite{eot}.

Generated images are usually scored by FID~\cite{fid}, SSIM~\cite{ssim} or LPIPS~\cite{lpips}. Evaluations through frozen networks report segmentation scores~\cite{pix2pix}, object-patch true-positive ratios~\cite{pc2image} or detection counts without matching~\cite{djadkin2023scene}. From sparse radar, the placement of each vehicle is the question, so we match boxes one-to-one, count false positives and restrict ground truth to the radar's region of interest.

%% file: tex/method.tex
\section{\ourmethod{}}\label{sec_method}

\begin{figure*}[tb!]
    \centering
    \includegraphics[width=1.0\textwidth]{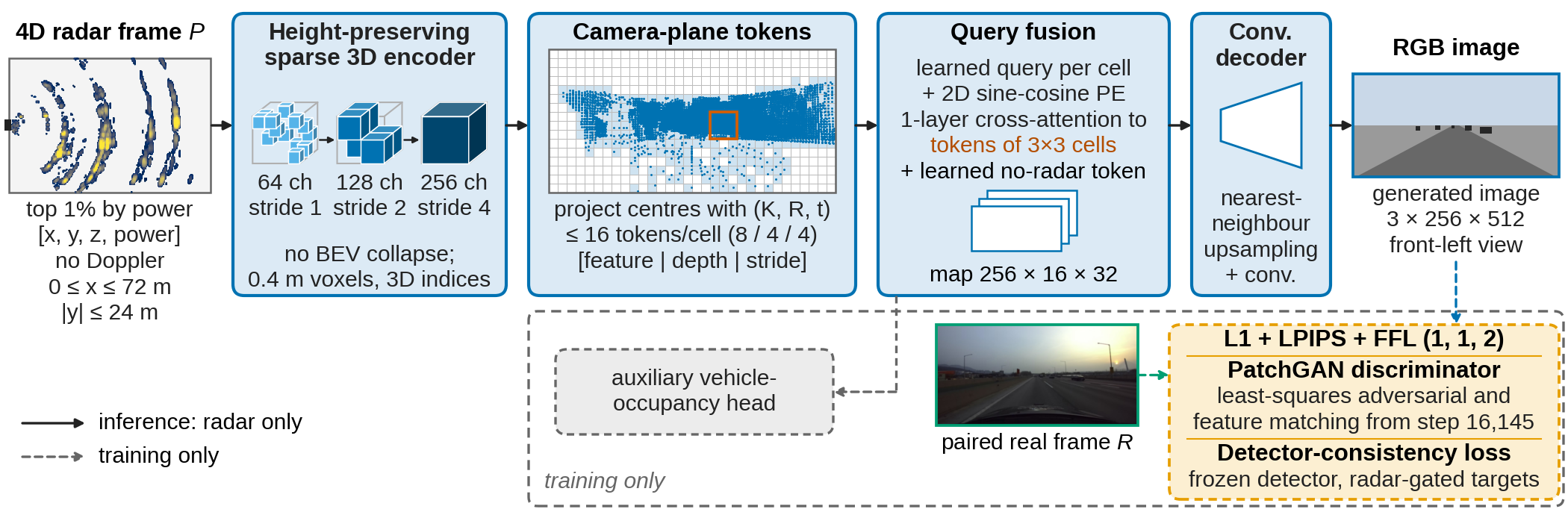}
    \caption{Overview of \ourmethod{}. The top 1\% of radar voxels by power are encoded by a height-preserving sparse 3D encoder, projected with the calibration $(\vect{K},\vect{R},\vect{t})$ into $16\times32$ camera-plane cells as tokens, fused per cell and decoded into a $256\times512$ image. Dashed: training-only losses and the auxiliary occupancy head. The output image is drawn schematically.}
    \label{fig_method}
\end{figure*}

\ourmethod{} maps one radar frame $P$ to a $256\times512$ front-left camera image $G(P)$ (Fig.~\ref{fig_method}) and is trained with image losses and a detector-consistency loss (Section~\ref{sec_method_dc}).

\subsection{Height-Preserving Sparse Encoder}\label{sec_method_encoder}

The input holds the top 1\% of radar voxels by power, each with $[x,y,z,\mathrm{power}]$ and no Doppler, inside the region of interest (ROI) $x\in[0,72]$\,m, $|y|\le24$\,m, $z\in[-2,7.6]$\,m. We voxelise it at 0.4\,m and encode it with an RTNH-style sparse convolutional encoder~\cite{rtnhplus} of three stages with 64, 128 and 256 channels at strides 1, 2 and 4. Detection encoders for this sensor collapse the vertical axis into a bird's-eye-view map; we keep all three stages as sets of active 3D voxels, so every feature retains the height at which the radar measured it and can be projected into the camera.

\subsection{Camera-Plane Tokens}\label{sec_method_tokens}

Every active voxel centre $\vect{p}$ of every stage is projected with the per-sequence calibration, the radar-to-camera rotation $\vect{R}$ and translation $\vect{t}$ and the intrinsics $\vect{K}$ of the undistorted $720\times1280$ image:
\begin{equation}
\label{eq_proj}
d\,[u,\,v,\,1]^{\top}=\vect{K}\,(\vect{R}\,\vect{p}+\vect{t}),\qquad
(r,c)=\Big(\Big\lfloor\frac{16\,v}{720}\Big\rfloor,\Big\lfloor\frac{32\,u}{1280}\Big\rfloor\Big),
\end{equation}
where $(r,c)$ indexes a $16\times32$ grid of camera-plane cells. Here $d$ is the camera-frame depth; voxels with $d\le0$ or outside the image are dropped.

Each cell stores up to 16 tokens: 8 from the finest stage and 4 from each coarser one, so that coarse features reach every occupied cell. Within a stage, a saturated cell keeps the first tokens in the output order of the sparse-convolution library. This order can differ between GPU runs, which changes the recall of \ourmethod{} by at most 0.006 between runs; we average five evaluation runs (Section~\ref{sec_exp_setup}). Because tokens are stored rather than summed, returns from different heights and depths that project into the same cell stay separate, and the fusion step below weighs them. A token is $[\,\vect{f}\mid d/80\,\mathrm{m}\mid s/4\,]$, with the stage feature $\vect{f}$ zero-padded to 256 channels, the depth $d$ of Eq.~\eqref{eq_proj} and the stage stride $s$.

\subsection{Token Fusion and Decoder}\label{sec_method_fusion}

Each cell fuses the tokens of its $3\times3$ neighbourhood (up to 144) into one feature. We use a learned query per cell with a positional encoding that attends to these tokens through one eight-head cross-attention layer and a feed-forward block. A learned no-radar token joins every key set and makes the absence of radar a learnable signal. The design is robust to this choice: a uniform average of the same tokens performs equally (Section~\ref{sec_res_abl}). The result is a $256\times16\times32$ feature map.

A convolutional decoder with four upsampling stages renders the $256\times512$ image. A training-only auxiliary head predicts vehicle occupancy on the $16\times32$ grid. The RGB path has 9.7 million parameters.

\subsection{Image Losses}\label{sec_method_objective}

The image losses are L1, perceptual (LPIPS)~\cite{lpips} and focal-frequency (FFL)~\cite{ffl} reconstruction losses, a binary cross-entropy loss $\mathcal{L}_{\mathrm{aux}}$ on the occupancy head with projected vehicle boxes as targets, and, from training step $t_0=16{,}145$, a single-scale PatchGAN~\cite{pix2pix} with least-squares~\cite{lsgan} and feature-matching~\cite{pix2pixhd} losses:
\begin{equation}
\label{eq_base}
\mathcal{L}_{\mathrm{G}}=\mathcal{L}_{\mathrm{rec}}+\mathcal{L}_{\mathrm{aux}}
+\mathbf{1}[t\ge t_0]\left(0.5\,\mathcal{L}_{\mathrm{adv}}+10\,\mathcal{L}_{\mathrm{FM}}\right),
\end{equation}
where $\mathcal{L}_{\mathrm{rec}}=\mathcal{L}_{1}+\mathcal{L}_{\mathrm{LPIPS}}+2\,\mathcal{L}_{\mathrm{FFL}}$ and $t$ is the training step.

\subsection{Radar-Gated Detector-Consistency Loss}\label{sec_method_dc}

\noindent\textbf{Teacher.}
The image losses reward similarity over the whole frame and do not ask whether a vehicle can be detected. We therefore add a loss under which a frozen detector must find in $G(P)$ the vehicles that it finds in the paired real image, restricted to vehicles observed by the radar. The detector is a COCO RetinaNet~\cite{retinanet} (ResNet-50 feature pyramid), used only in training; its car, bus and truck detections on the real training images with scores $\ge0.05$ are cached.

\noindent\textbf{Radar Gate.}
A cached detection is a \emph{positive} when its score is $\ge0.20$ and it matches one-to-one (IoU $\ge0.3$) the projected box of a labelled vehicle centred in the radar's region of interest whose 3D box, grown by 0.5\,m, contains at least one input radar point; the target box is the detector's. Other cached detections and labelled boxes without a positive are \emph{ignore} regions, and the rest is \emph{background}. The generator is thus never asked for a vehicle that the radar did not observe.

\noindent\textbf{Views.}
The detector reads $G(P)$ in two views. The \emph{band} view crops rows $[112,160)$, which contain at least 99\% of the training vehicle boxes with a square-root area under 32 pixels and which the detector's stock transform enlarges $\times2.60$, the factor that a full frame receives at evaluation. The \emph{native} view passes the full frame at scale 1. Each sample and view is randomly warped (scale $\mathcal{U}(0.9,1.1)$, shift $\mathcal{U}(-8,8)$ pixels) with its targets~\cite{eot}.

\noindent\textbf{Loss.}
Anchors are assigned by the RetinaNet rule~\cite{retinanet} (foreground at IoU $\ge0.5$ with a positive, background below 0.4; anchors on ignore regions receive no loss). For sample $i$ of batch $\mathcal{B}$ and view $v\in\mathcal{V}$, let $A^{+}_{iv}$ and $A^{-}_{iv}$ be the foreground and background anchors and $N_{iv}=\max(1,|A^{+}_{iv}|)$. With $s_{a,c}$ the logit of anchor $a$ for class $c\in\mathcal{C}=\{\text{car},\text{bus},\text{truck}\}$, $\hat b_a$ its decoded box, $(b^{\ast}_a,c_a)$ the box and class of its positive, the sigmoid focal loss $\mathrm{FL}$~\cite{retinanet} and the generalised-IoU loss~\cite{giou},
\begin{equation}
\label{eq_dc}
\begin{split}
\mathcal{L}_{\mathrm{dc}}&=\frac{1}{|\mathcal{B}||\mathcal{V}|}\sum_{i,v}\frac{1}{N_{iv}}\Big[\sum_{a\in A^{+}_{iv}}\mathrm{FL}(s_{a,c_a},1)\\
&\quad+\sum_{a\in A^{+}_{iv}}\mathcal{L}_{\mathrm{GIoU}}(\hat{b}_a,b^{\ast}_a)+\sum_{a\in A^{-}_{iv}}\sum_{c\in\mathcal{C}}\mathrm{FL}(s_{a,c},0)\Big].
\end{split}
\end{equation}
The last sum is the \emph{background term}, which penalises vehicle detections where no target lies. Gradients reach the generated image only; the detector is not used at inference.

\noindent\textbf{Schedule and Weight.}
The full objective is
\begin{equation}
\label{eq_total}
\mathcal{L}=\mathcal{L}_{\mathrm{G}}+\lambda(t)\,\mathcal{L}_{\mathrm{dc}},
\end{equation}
with $\lambda(t)=0$ before $t_0$ and a linear ramp over 2,000 steps to $\lambda=0.0362$ afterwards. This weight sets the norm of the gradient of $\lambda\mathcal{L}_{\mathrm{dc}}$ with respect to the generated image to 0.6 times that of $\mathcal{L}_{\mathrm{rec}}$, measured on 50 training batches; it was fixed on the validation split and never tuned on a test metric.

%% file: tex/experiments.tex
\section{Experiments}\label{sec_exp}

\begin{table*}[tb!]
    \caption{Results on the held-out test split (1,430 frames; means over three seeds). $\mathcal{L}_{\mathrm{dc}}$: detector-consistency loss. Detection columns use the frozen evaluator FRCNN-v1 unless another detector is named. $\dagger$: added after the main evaluation.}
    \label{tab_main}
    \centering
    \setlength{\tabcolsep}{1.9pt}
    \resizebox{\textwidth}{!}{%
    \begin{tabular}{l|cccc|cc|cccc|cc|cc}
        \hline\hline
        \multirow{2}{*}{Model} & \multicolumn{4}{c|}{Full-frame similarity} & \multicolumn{2}{c|}{Vehicle regions} & \multicolumn{4}{c|}{Vehicle detection} & \multicolumn{2}{c|}{Recall, other detectors} & \multicolumn{2}{c}{Recall by stratum} \\
        & LPIPS$\downarrow$ & SSIM$\uparrow$ & PSNR$^{\dagger}\uparrow$ & FID$\downarrow$ & LPIPS$^{\dagger}\downarrow$ & Crop-FID$\downarrow$ & Recall$\uparrow$ & Prec.$\uparrow$ & FP/fr.$\downarrow$ & AP$_{50}\uparrow$ & FRCNN-v2 & FCOS & $<$2 cells & $\ge$30\,m \\
        \hline
        Real image & -- & -- & -- & -- & -- & -- & 0.2833 & 0.1085 & 6.5245 & -- & 0.2611 & 0.2441 & 0.2887 & 0.2883 \\
        \hline
        \ourmethod{} (ours) & 0.3151 & 0.7905 & 19.7402 & 69.2978 & 0.4169 & 32.3403 & 0.1131 & 0.0413 & 7.3595 & 0.0239 & 0.0977 & 0.1230 & 0.0755 & 0.0633 \\
        \ourmethod{} w/o $\mathcal{L}_{\mathrm{dc}}$ & 0.3201 & 0.7870 & 19.6093 & 75.9796 & 0.4243 & 35.1853 & 0.0665 & 0.0345 & 5.3197 & 0.0115 & 0.0467 & 0.0764 & 0.0477 & 0.0443 \\
        \hline
        Raster U-Net & 0.4106 & 0.6803 & 14.5404 & 99.6208 & 0.4512 & 32.5042 & 0.0669 & 0.0298 & 6.1662 & 0.0068 & 0.0572 & 0.0721 & 0.0759 & 0.0747 \\
        Raster U-Net + $\mathcal{L}_{\mathrm{dc}}$ & 0.4112 & 0.6826 & 14.6327 & 97.5546 & 0.4509 & 31.8450 & 0.0935 & 0.0406 & 6.1277 & 0.0126 & 0.0771 & 0.0995 & 0.0856 & 0.0821 \\
        \hline\hline
    \end{tabular}}
\end{table*}

\begin{figure}[tb!]
    \centering
    \includegraphics[width=1.0\columnwidth]{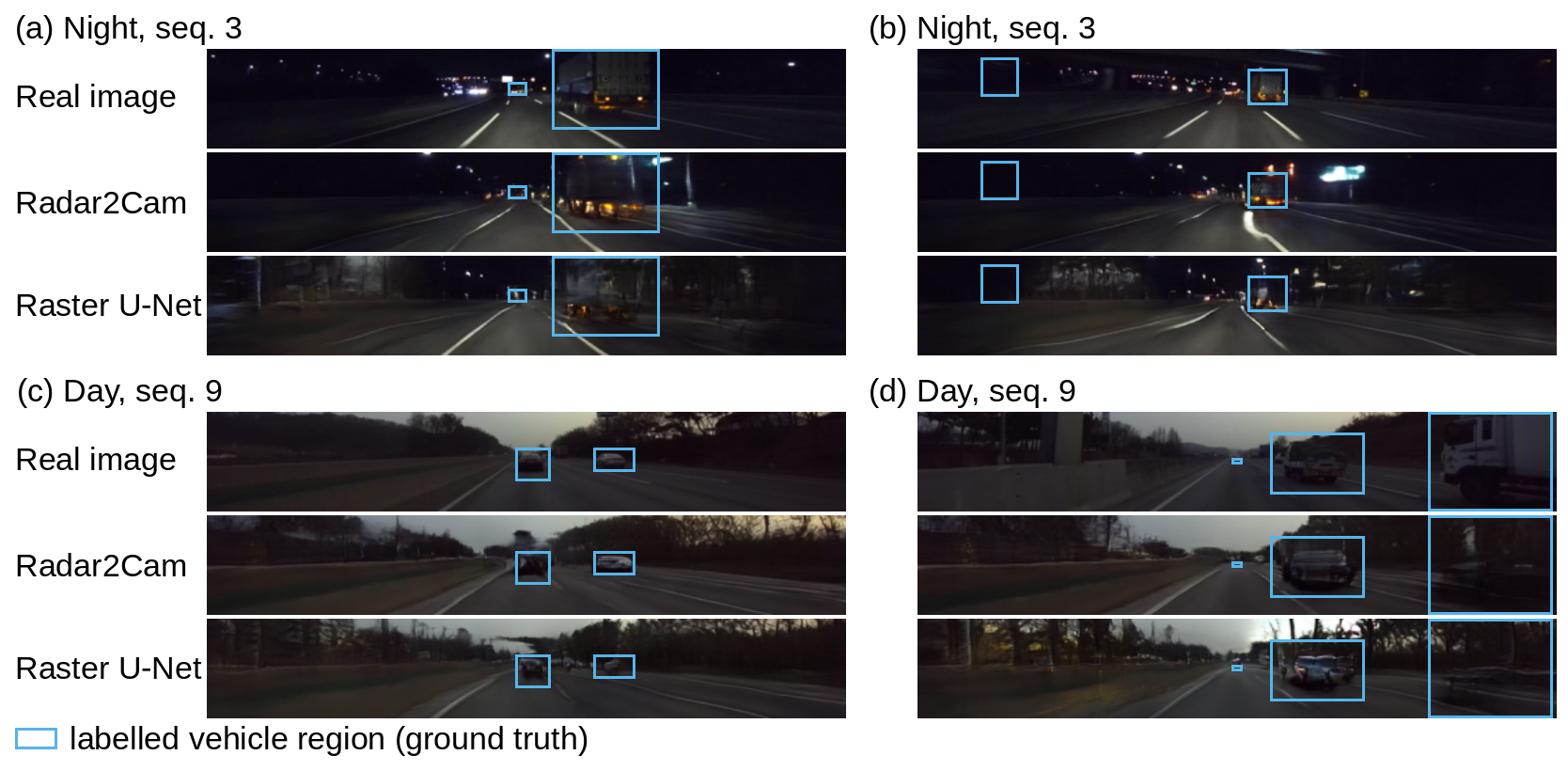}
    \caption{Qualitative test results: real image, \ourmethod{} and the raster U-Net baseline (image rows 96--175; seed 2024). Boxes mark the labelled vehicle regions. For each test sequence, two of the three frames (at least 5\,s apart) with the largest surplus of regions that the frozen evaluator matches for \ourmethod{} over the raster U-Net are shown.}
    \label{fig_qual}
\end{figure}

\subsection{Experimental Setup}\label{sec_exp_setup}

\noindent\textbf{Dataset.}
On K-Radar~\cite{kradar}, the target is the undistorted $720\times1280$ front-left image resampled to $256\times512$. Vehicle ground truth comes from the refined v2.0 Sedan and Bus-or-Truck 3D labels of the devkit~\cite{kradar_devkit}: the projected boxes are drawn into the image and each connected region ($\ge16$ pixels) is one \emph{vehicle region}, so vehicles whose projections overlap form one region. Regions with a vehicle centred in the ROI are scored; the others are ignored. The same ground truth scores real and generated images.

\noindent\textbf{Protocol.}
The devkit split assigns alternating quarters of each sequence to training and testing~\cite{kradar_devkit}, so both share every sequence. We instead split the 19 clear-weather training sequences by sequence: 15 for training (5 at night; 10,342 frames), sequences 8 and 16 for validation (1,145 frames) and the highway sequences 3 (night) and 9 (day) for testing (1,430 frames, 4,006 vehicle regions, 162 tracks). The split, evaluator and metrics were fixed before training, and the main comparison of Table~\ref{tab_main} comes from a single pass over the test split; analyses added afterwards are marked with $\dagger$.

\noindent\textbf{Compared Models.}
\ourmethod{} is the generator of Section~\ref{sec_method} trained with Eq.~\eqref{eq_total}; \emph{w/o $\mathcal{L}_{\mathrm{dc}}$} uses the image losses only. The raster U-Net baseline follows Djadkin~\cite{djadkin2023scene}: the radar points are projected with the same calibration onto a $256\times512$ raster with four channels (maximum log power, minimum depth, log point count and maximum height), and a five-level Attention U-Net~\cite{attention_unet} maps it to RGB. It is trained with the same image losses and recipe and, as a further baseline, with the detector-consistency loss at the same gradient share. Its RGB path has 34.9 million parameters against 9.7 million for \ourmethod{}.

\noindent\textbf{Metrics.}
Image similarity to the paired real image is measured with LPIPS, SSIM, PSNR and FID~\cite{fid}, and on vehicles with LPIPS inside the labelled vehicle regions and a vehicle-crop FID. For detection, a COCO Faster R-CNN~\cite{fasterrcnn,coco} (FRCNN-v1), fixed before method design, is the \emph{frozen evaluator}: its car, bus and truck detections scoring $>0.3$ are matched one-to-one to the bounding boxes of the vehicle regions at IoU $>0.5$. We report recall, precision and false positives per frame (FP/frame) as means of five evaluation runs, AP$_{50}$, recall under two further COCO detectors, FRCNN-v2~\cite{det_transfer_vit} and FCOS~\cite{fcos}, and recall in two strata (square-root area $<32$ pixels, i.e.\ under two token cells; distance $\ge30$\,m). The evaluator is never used in training; FRCNN-v2 shares no weight with the RetinaNet of the loss and is the weight-disjoint check.

\noindent\textbf{Statistics.}
Differences are taken between models of the same seed and averaged over three seeds. Their 95\% confidence intervals (CI) are percentile intervals of 20,000 bootstrap replicates that resample seeds and, within each sequence, frame blocks~\cite{circular_bootstrap}.

\noindent\textbf{Implementation Details.}
All models were trained for 64k steps with batch size 4 at seeds 2024--2026. Stochastic weight averaging~\cite{swa} combines the 11 snapshots from 44k to 64k; no metric selected a checkpoint.

\subsection{Main Results}\label{sec_res_main}

\noindent\textbf{Vehicle Detectability.}
On real images the frozen evaluator recovers 0.2833 of the vehicle regions (Table~\ref{tab_main}). On \ourmethod{}'s images, generated from radar alone, it recovers 0.1131, against 0.0669 for the raster U-Net: a gain of \ensuremath{+0.0462} (95\% CI \ensuremath{[+0.0183, +0.0773]})$^{\dagger}$ that is positive in each of the three seeds. The order is the same under FRCNN-v2, which shares no weight with the training detector (0.0977 against 0.0572), and under FCOS. The gain comes with more detections: 7.3595 false positives per frame against 6.1662 for the baseline and 6.5245 for real images.

\noindent\textbf{Recall at Matched False Positives.}
To test whether the gain only reflects more detections, we raise the evaluator's score threshold for \ourmethod{} until its false positives per frame fall to those of the compared model$^{\dagger}$. Matched to the raster U-Net, it still recovers 0.1071 of the vehicle regions against 0.0669 (\ensuremath{+0.0402}, CI \ensuremath{[+0.0129, +0.0706]}, positive in every seed); matched to the model without the loss, the gain is \ensuremath{+0.0363} (CI \ensuremath{[+0.0111, +0.0668]}).

\noindent\textbf{Role of the Detector-Consistency Loss.}
Trained with the image losses only, \ourmethod{} reaches the recall of the baseline (0.0665). The loss adds \ensuremath{+0.0466} (CI \ensuremath{[+0.0208, +0.0774]}, positive in every seed) and 2.0398 false positives per frame. It is not specific to our generator: added to the raster U-Net, it raises recall from 0.0669 to 0.0935 (\ensuremath{+0.0266}, CI \ensuremath{[+0.0070, +0.0532]}) at unchanged false positives. With the loss on both models, \ourmethod{} keeps the higher recall (\ensuremath{+0.0196}, CI \ensuremath{[-0.0078, +0.0484]})$^{\dagger}$, a difference that is clear in the night sequence (see below), and it is far closer to the real image (LPIPS 0.3151 against 0.4112).

\noindent\textbf{Image Quality.}
\ourmethod{} is closer to the real image than the raster U-Net in every full-frame score (LPIPS 0.3151 against 0.4106, PSNR 19.7402 against 14.5404\,dB), and the loss does not trade similarity for detectability: every score is at least as good as without it.

\noindent\textbf{Evaluator Check.}
Of the vehicle regions, 89.2\% contain radar returns; on these, recall is 0.1268 against 0.3150 on real images$^{\dagger}$, and in the others \ourmethod{} renders no detectable vehicle, in line with the radar gate. The IoU criterion is strict for regions drawn from projected 3D boxes: at IoU $>0.3$ the evaluator recovers 0.6353 on real images and 0.3767 for \ourmethod{} (0.2199 without the loss)$^{\dagger}$. The false positives are dominated by a band around the calibrated horizon, beyond the label range (4.5573 of the 6.5245 per frame on real images, 1.8800 of the 2.0398 added by the loss); outside it, \ourmethod{} has fewer false positives than real images (1.8180 against 1.9671).

\noindent\textbf{Efficiency.}
\ourmethod{} needs 3.6 times fewer RGB-path parameters than the raster U-Net and 42\% fewer operations per frame; a frame takes 47.4\,ms against 30.8\,ms on one RTX 2080 SUPER (21.1 frames per second, twice the radar frame rate).

\noindent\textbf{Night and Day$^{\dagger}$.}
Against the raster U-Net with the loss, \ourmethod{} reaches about twice the recall at night (sequence 3: 0.1794 against 0.0876; \ensuremath{+0.0917}, CI \ensuremath{[+0.0302, +0.1814]}, positive in every seed) and is level by day (sequence 9: 0.0921 against 0.0954); against the baseline it is closer to the real image in both (LPIPS 0.3028 against 0.4516 at night, 0.3238 against 0.3813 by day). A control separates what the radar and the calibration contribute. Given their own radar and the calibration of the other test sequence, the night frames are rendered as daytime scenes (PSNR 7.0746\,dB at night, LPIPS 0.5453 overall), while recall stays at 0.1223 and, in the night sequence, rises to 0.2985. Vehicle content and scene appearance are thus separate: the vehicles follow the radar, whereas the day or night appearance follows the per-sequence calibration. Part of the full-frame similarity rests on this cue; an explicit time-of-day input would remove it.

\subsection{Radar Grounding}\label{sec_res_radar}

\begin{table}[tb!]
    \caption{Radar-input controls on the test split (seed means): measured radar, radar of the frame 5\,s away (shifted), radar of the other test sequence (shuffled), measured radar without the points inside the labelled vehicle boxes (no veh.) and no points (empty). $\dagger$: added after the main evaluation.}
    \label{tab_radar}
    \centering
    \setlength{\tabcolsep}{2.5pt}
    \begin{tabular}{l|ccccc}
        \hline\hline
        & Measured & Shifted$^{\dagger}$ & Shuffled & No veh.$^{\dagger}$ & Empty \\
        \hline
        \multicolumn{6}{l}{\ourmethod{} (ours)} \\
        Recall$\uparrow$ & 0.1131 & 0.0450 & 0.0259 & 0.0111 & 0.0060 \\
        LPIPS$^{\dagger}\downarrow$ & 0.3151 & 0.3281 & 0.3506 & -- & 0.4984 \\
        PSNR$^{\dagger}\uparrow$ & 19.7402 & 19.2349 & 18.2898 & -- & 11.4961 \\
        \hline
        \multicolumn{6}{l}{Raster U-Net} \\
        Recall$\uparrow$ & 0.0669 & 0.0335 & 0.0194 & 0.0172 & 0.0000 \\
        \hline\hline
    \end{tabular}
\end{table}

\noindent\textbf{Generated Vehicles Follow the Measured Radar.}
Table~\ref{tab_radar} feeds each model radar that does not belong to the frame. With radar taken 5\,s away in the same sequence, \ourmethod{}'s recall falls from 0.1131 to 0.0450; with radar from the other test sequence it falls to 0.0259, and with no points to 0.0060. Radar from another sequence gives the chance level of the protocol. The loss leaves this level unchanged (0.0255 without it, Table~\ref{tab_abl_loss}), so its whole gain is tied to the measured radar. The last control keeps the measured frame and removes only the radar points inside the labelled vehicle boxes. Recall then falls to 0.0111, a tenth of its value, in every seed, although every other return is unchanged. The detected vehicles therefore depend on the radar returns of those vehicles in the same frame: the loss does not teach the generator to paint vehicles irrespective of the radar. Radar from another frame costs \ourmethod{} only 0.013 to 0.036 in LPIPS, so most of its similarity lies in how it renders the scene as a whole (road, sky and illumination).

\subsection{Ablation}\label{sec_res_abl}

\begin{table}[tb!]
    \caption{Ablation of the detector-consistency loss on the test split (seed means; $^{\ast}$: two seeds). Small: recall of regions under two cells; Shuf.: recall with the radar of the other test sequence.}
    \label{tab_abl_loss}
    \centering
    \resizebox{\columnwidth}{!}{%
    \begin{tabular}{l|ccccc}
        \hline\hline
        Variant & Recall & Prec. & FP/frame & Small & Shuf. \\
        \hline
        \ourmethod{} (full) & 0.1131 & 0.0413 & 7.3595 & 0.0755 & 0.0259 \\
        w/o band view$^{\ast}$ & 0.1054 & 0.0489 & 5.7451 & 0.0473 & -- \\
        w/o radar gate & 0.1317 & 0.0463 & 7.7649 & 0.0873 & 0.0373 \\
        w/o background term$^{\ast}$ & 0.1474 & 0.0442 & 8.9605 & 0.1155 & -- \\
        Crop LPIPS instead & 0.0753 & 0.0328 & 6.2241 & 0.0639 & -- \\
        w/o $\mathcal{L}_{\mathrm{dc}}$ & 0.0665 & 0.0345 & 5.3197 & 0.0477 & 0.0255 \\
        \hline\hline
    \end{tabular}}
\end{table}

\noindent\textbf{Components of the Loss.}
Table~\ref{tab_abl_loss} removes one component of the detector-consistency loss at a time. An image-similarity loss on the same vehicles does not replace the detector: with an LPIPS loss on crops around the same positives, recall stays at 0.0753, near the model without the loss (0.0665; the full model is \ensuremath{+0.0378} higher, CI \ensuremath{[-0.0031, +0.0808]}). The band view raises the recall of small vehicle regions (\ensuremath{+0.0283} over the same seeds, CI \ensuremath{[+0.0006, +0.0573]}). The background term removes 1.7641 false positives per frame (CI \ensuremath{[-3.3283, -0.0772]}) and gives up recall in exchange. The radar gate keeps the supervision on what the radar observed: without it, the recall obtained with radar from the other sequence rises to 0.0373, and with it this recall returns to the chance level of the model without the loss (0.0259; difference \ensuremath{+0.0114}, CI \ensuremath{[-0.0052, +0.0302]}), at a cost in recall with the measured radar (0.1317 to 0.1131).

\noindent\textbf{Generator Ablation.}
We retrain the generator with one component changed, at three seeds$^{\dagger}$. Setting every radar point to the median training height of 2.2\,m removes height from the 3D features and the token positions: recall falls from 0.0665 to 0.0421 without the loss (CI of the difference \ensuremath{[-0.0451, -0.0040]}) and from 0.1131 to 0.0936 with it (CI \ensuremath{[-0.0494, +0.0064]}; lower in every seed) and from 0.1794 to 0.0922 in the night sequence (CI \ensuremath{[-0.1934, -0.0125]}; one of six strata examined). Averaging the encoder features over height while every token stays at its measured height leaves recall at 0.1102 (CI \ensuremath{[-0.0266, +0.0195]}): height acts through where the tokens are placed on the camera plane. The design is robust to the fusion rule: a uniform mean in place of the attention weights gives 0.1158 (CI \ensuremath{[-0.0165, +0.0224]}) with 0.6541 fewer false positives per frame (CI \ensuremath{[-1.1891, -0.0628]}); we report the attention variant because it was fixed before the test evaluation.

\subsection{Qualitative Results and Adverse Weather}\label{sec_res_qual}

\noindent\textbf{Test Frames.}
In Fig.~\ref{fig_qual}, \ourmethod{} renders labelled vehicles that the frozen evaluator finds. At night, in (a) and (b), it renders a dark scene with lit vehicle lights inside the labelled regions, whereas the raster U-Net renders a dusk-like scene in (a).

\begin{figure}[tb!]
    \centering
    \includegraphics[width=1.0\columnwidth]{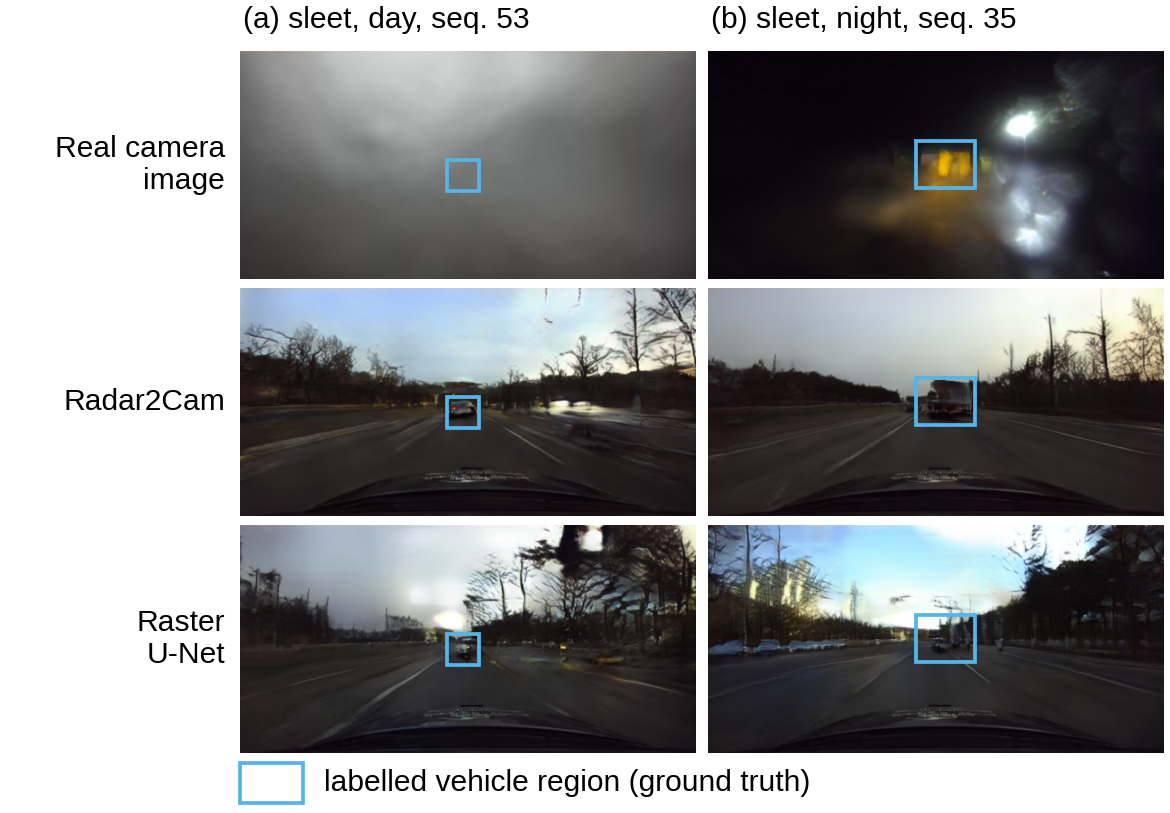}
    \caption{Sleet frames outside the clear-weather training distribution, by day and at night: real camera image, \ourmethod{} and raster U-Net (seed 2024). Boxes mark labelled vehicle regions. For each condition, the frame is one in which \ourmethod{}'s image yielded a detected vehicle at a labelled position in both scoring runs while the camera image yielded none.}
    \label{fig_adverse}
\end{figure}

\noindent\textbf{Adverse Weather.} In Fig.~\ref{fig_adverse}, where sleet and glare cover the camera image, \ourmethod{} renders vehicles at the labelled positions from radar alone. On 2,159 labelled sleet and heavy-snow frames outside the clear-weather training distribution, the evaluator recovers only 0.0665 of the vehicle regions in the camera image and none in the 572 frames in which the camera image is obscured. The images of \ourmethod{} yield 0.0446 overall, against 0.0160 for the raster U-Net and 0.0205 with the same loss (above both in every seed), and 0.0234 in the obscured frames against 0.0023 and 0.0051. With 6.0065 false positives per frame against 0.29 for the camera image, the generated view complements the camera rather than replaces it.

%% file: tex/conclusion.tex
\section{Conclusion}\label{sec_conclusion}

We presented a radar-gated detector-consistency loss and \ourmethod{}, a 4D-radar-to-camera generator with height-preserving camera-plane tokens. On a held-out highway test, the loss brings vehicle recall for both generators (0.113 for \ourmethod{}, 0.094 for the raster U-Net, 0.067 without the loss), also under a weight-disjoint detector and at matched false positives, and its gain is tied to the measured radar. The generator brings image similarity at 28\% of the parameters and, with the loss on both, about twice the recall in the night sequence. Similarity scores alone do not show whether a generated view is usable, so we recommend reporting box-matched detection results next to them. The generated view gives radar measurements an intuitive form that keeps the vehicles when the camera image degrades; feeding it to camera-based models such as vision-language-action models, an explicit time-of-day input instead of a calibration cue, a finer token grid, training on adverse weather and more held-out sequences are the next steps.